\documentclass[conference]{IEEEtran}
\IEEEoverridecommandlockouts
\usepackage{cite}
\usepackage{amsmath,amssymb,amsfonts}
\usepackage{algorithmic}
\usepackage{algorithm}
\usepackage{graphicx}
\usepackage{textcomp}
\usepackage{xcolor}
\usepackage{multirow} %
\def\BibTeX{{\rm B\kern-.05em{\sc i\kern-.025em b}\kern-.08em
    T\kern-.1667em\lower.7ex\hbox{E}\kern-.125emX}}
\ifCLASSOPTIONcompsoc
\usepackage[caption=false,font=normalsize,labelfon
t=sf,textfont=sf]{subfig}
\else
\usepackage[caption=false,font=footnotesize]{subfig}
\fi
\usepackage{tikz}
\newcommand*\circled[1]{\tikz[baseline=(char.base)]{
            \node[shape=circle,draw,inner sep=0.1pt] (char) {#1};}}
\usepackage[hidelinks]{hyperref}
\hypersetup{
  pdftitle={HSFL: Efficient and Privacy-Preserving Offloading for Split and Federated Learning in IoT Services},
  pdfauthor={Ruijun Deng, Xin Du, Zhihui Lu, Qiang Duan, Shih-Chia Huang, and Jie Wu}
}
\begin{document}

\title{HSFL: Efficient and Privacy-Preserving Offloading for Split and Federated Learning in IoT Services\\
\thanks{Corresponding authors: Zhihui Lu and Xin Du.\par
This is the author's accepted manuscript. Published in the 2023 IEEE International
Conference on Web Services (ICWS), pp.~658--668.
DOI \href{https://doi.org/10.1109/ICWS60048.2023.00084}{10.1109/ICWS60048.2023.00084}.\par
\textcopyright{} 2023 IEEE. Personal use of this material is permitted.
Permission from IEEE must be obtained for all other uses, in any current or future
media, including reprinting/republishing this material for advertising or
promotional purposes, creating new collective works, for resale or redistribution
to servers or lists, or reuse of any copyrighted component of this work in
other works.}
}

\author{
\IEEEauthorblockN{Ruijun Deng\IEEEauthorrefmark{2}\IEEEauthorrefmark{3},
Xin Du\IEEEauthorrefmark{2}\IEEEauthorrefmark{3}\IEEEauthorrefmark{1},
Zhihui Lu\IEEEauthorrefmark{2}\IEEEauthorrefmark{4}\IEEEauthorrefmark{1}, 
Qiang Duan\IEEEauthorrefmark{5}, and
Shih-Chia Huang\IEEEauthorrefmark{6},
and Jie Wu\IEEEauthorrefmark{2}}
\IEEEauthorblockA{\IEEEauthorrefmark{2}School of Computer Science,
Fudan University, Shanghai, China}
\IEEEauthorblockA{\IEEEauthorrefmark{3} Engineering Research Center of Cyber Security Auditing and Monitoring, Ministry of Education, Shanghai, China}
\IEEEauthorblockA{\IEEEauthorrefmark{4}Shanghai Blockchain Engineering Research Center, Shanghai, China.}
\IEEEauthorblockA{\IEEEauthorrefmark{5}Information Sciences \& Technology Department, Pennsylvania State University, Abington, PA, USA}
\IEEEauthorblockA{\IEEEauthorrefmark{6}Department of Electronic Engineering, National Taipei University of Technology, Taiwan}
\IEEEauthorblockA{Email: \{rjdeng18, xdu20, lzh\}@fudan.edu.cn, qduan@psu.edu, schuang@ntut.edu.tw, jwu@fudan.edu.cn}
}
\maketitle

\begin{abstract}

Distributed machine learning methods like Federated Learning (FL) and Split Learning (SL) meet the growing demands of processing large-scale datasets under privacy restrictions. Recently, FL and SL are combined in hybrid SL-FL (SFL) frameworks to exploit both methods' advantages to facilitate ubiquitous intelligence in the Internet of Things (IoT), for example, smart finance. 
Despite its significant impact on the performance and costs of SFL, model decomposition that splits an ML model into the client-server pair has not been sufficiently studied, especially for SFL in a large-scale dynamic IoT environment.
In this paper, we propose a new SFL framework HSFL with a lightweight model decomposition method to offload a part of model training to the edge server. Specifically, we develop a method for estimating the training latency of HSFL and designed a metric for measuring privacy leakage in HSFL, based on which we formulate model decomposition in HSFL as an optimization problem with privacy protection as a constraint. Then, we transform the formulated problem into a contextual bandit problem and design an efficient algorithm to solve it. 
We have conducted thorough evaluations of the proposed HSFL framework through extensive experiments on a prototype testbed and a simulation platform. The experimental results validate the superiority of HSFL over the state-of-the-art benchmarks in terms of training latency, efficiency, scalability, and privacy protection.
\end{abstract}


\section{Introduction}

\begin{figure}[!tbp]
\centerline{\includegraphics[width=9cm]{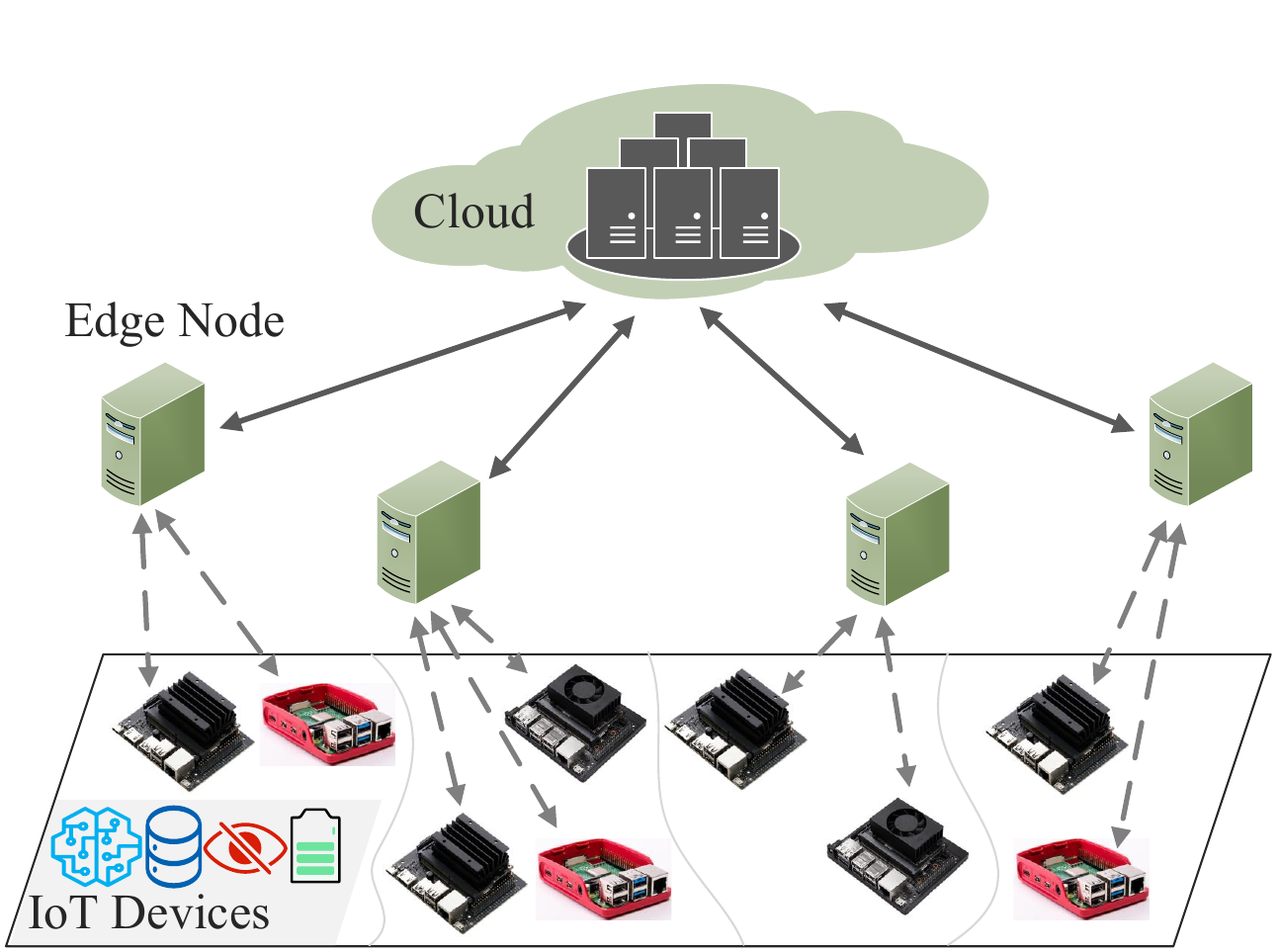}}
\caption{Illustration of end-edge-cloud architecture for intelligent IoT services.}
\label{fig:end-edge-cloud-scenario}
\end{figure}

Internet of Things (IoT) generates a huge amount of data that can be exploited by Machine Learning (ML) techniques for provisioning a wide range of intelligent services such as financial services \cite{cao2022ai}, smart transportation\cite{liu2022energy, lu2020blockchain}, and smart home\cite{zhao2020privacy}. 
The end-edge-cloud architecture (Fig.~\ref{fig:end-edge-cloud-scenario}) has become the backbone infrastructure for intelligent IoT applications \cite{ullah2021fedfly, zhou2019edge, 9284088, wang2023fededge}.
In this architecture, end-user devices offload computing tasks to edge nodes and/or the cloud data center for processing.
The edge nodes are typically implemented based on various network devices (e.g., access points and IoT gateways) in wireless networks, thus often having constrained computational and communication resources. Conventional ML techniques require the data generated on user/end devices to be transmitted to a central site (e.g., the cloud server), which not only compromises the privacy protection of user data but also consumes huge bandwidth in the IoT network. Therefore, the highly distributed and resource-constrained edge-cloud computing architecture calls for new efficient and privacy-preserving ML methods for smart service provisioning in IoT. 

Federated Learning (FL) \cite{mcmahan2017communication} and Split Learning (SL)\cite{gupta2018distributed} are two recently developed distributed learning frameworks for addressing the challenges of data privacy and resource efficiency. In each round of FL, user devices/clients use their individual data to train and upload to the server the local models in parallel. And then, the server aggregates the received local models into a global model. Instead of transmitting raw data from user devices to the server, FL exchanges model parameters between clients and the server thus protecting user data privacy and saving network bandwidth. However, FL requires each client to train a complete ML model, which could be overwhelming to some resource-constrained IoT devices, especially for training complex models such as DNNs. SL splits the ML model into two sub-models that are respectively trained on the client and server. By offloading part of the model training task from clients to the server, SL enables resource-constrained IoT devices to participate in the collaborative training of large models. However, in vanilla SL, multiple clients collaborate with the same server in a sequential way for model training thus introducing extra training latency and limiting SL scalability. 

The synergy of FL and SL (i.e., Hybrid SL-FL or SFL), which may combine the advantages of both learning methods and mitigate their respective limitations, recently became an active research topic for facilitating ML in resource-constrained IoT environments \cite{abedi2020fedsl, chopra2021adasplit, han2021accelerating, thapa2022splitfed, turina2020combining, wu2022fedadapt, duan2022combined}. The principle of SFL is to enable parallelism and model aggregation \cite{wang2023flexifed} in SL by applying FL. For example, Thapa {\sl et. al.} \cite{thapa2022splitfed} proposed SplitFed, which attempts to amalgamate FL and SL by letting both client-side models forward data in parallel and then be aggregated using FedAvg \cite{mcmahan2017communication}. SplitFed has two variants, depending on the match between the server-side and client-side models, (i.e., one-to-one (SplitFedv1) or one-for-all (SplitFedv2)). 

Model decomposition is a critical aspect of SL and SFL, as it directly affects training costs such as latency and privacy leakage \cite{duan2022combined,9885778}.
One common approach is static decomposition, which either assumes a given Split Point (SP) \cite{thapa2022splitfed} or leverages the design structures of specific models (e.g., BERT model \cite{tian2022fedbert}) for model splitting. The solutions in this category generate identical sub-models for all participating devices during the entire training process, which lack adaptability to heterogeneous device capabilities and dynamic network status in the IoT environment. 
Recently, an adaptive approach for SP decisions has been leveraged in some SFL frameworks, e.g., FedAdapt \cite{wu2022fedadapt}, FedSyL \cite{jiang2022fedsyl}, and ARES \cite{samikwa2022ares}. This approach comprises two phases---an offline profiling phase that conducts a few rounds of training to collect information about the task (e.g., participant capabilities and model-training workloads) and then the online phase that uses the collected information to predict the training cost and selects the SP for minimizing the cost in each training round. 
However, this type of approach requires a laborious offline profiling phase to get enough data for training an SP-selection model or record the layer-wise latency directly for each end device, which is inefficient and prone to large errors when deployed on a new system \cite{eshratifar2019jointdnn}. 
Also, current privacy protection in adaptive model splitting (e.g., the scheme proposed in FedSyL) is based on a heuristic analysis of privacy leakage and thus needs to be further enhanced.

In order to overcome the aforementioned limitations, we propose the HSFL framework that enables efficient and privacy-preserving model decomposition to adaptively offload part of model training from clients to the server in SFL. We leverage an efficient contextual bandit learning algorithm (Linear Upper Confidence Bound, the so-called LinUCB  \cite{li2010contextual}) to find an optimal SP for each client in every training round that minimizes training latency while maintaining privacy protection. We adopt an inverse-model-based data reconstruction method \cite{he2019model} and the SSIM metric to evaluate the privacy leakage of various SP selections. 
Furthermore, the proposed HSFL can be extended to a hierarchical structure that fully utilizes the end-edge-cloud computing architecture in IoT for supporting large-scale SFL applications. By applying these techniques, HSFL achieves advantages in the following aspects: i) reduced training latency for faster model convergence, ii) efficient model decomposition with less overhead for adaptive model split, iii) flexible and scalable model decomposition adapting to the heterogeneous client capabilities, iv) privacy-preserving model split that bounds the privacy leakage risk to a given level. These advantages of the proposed HSFL framework may greatly facilitate hybrid SL-FL for intelligent service provisioning in the resource-constrained IoT environment with heterogeneous devices and dynamic networks.

Specifically, the main contributions we make in this paper are summarized as follows.
\begin{itemize}
\item We propose a novel hybrid SL-FL framework HSFL that is able to adaptively decompose an ML model into client-side and server-side sub-models for individual user devices. We also extend the HSFL framework to a hierarchical structure that caters to the end-edge-cloud computing architecture in a large-scale IoT environment. 

\item We develop an efficient contextual bandit learning-based scheme to adaptively determine the optimal SPs for individual clients. The proposed splitting scheme can minimize training latency while preserving data privacy with low computational overheads and thus is applicable to resource-constrained IoT devices.

\item We propose a metric called inverse efficacy to evaluate privacy leakage caused by different selections of SP and apply this metric in our model-splitting scheme to ensure privacy protection in the HSFL framework. %

\item We conduct extensive experiments in a real testbed and thorough simulations on a high-performance computing platform to evaluate the performance of the proposed HSFL framework. The obtained results show that HSFL outperforms the state-of-the-art benchmarks in terms of learning performance, efficiency, scalability, and privacy protection.
\end{itemize}

The remainder of this paper is organized as follows. Section \ref{sec2} reviews related works on hybrid SL-FL frameworks, ML model decomposition, and privacy protection in SFL. Section \ref{sec3} first describes the HSFL framework and its hierarchical extension and then presents the modeling, problem formulation, and algorithm for efficient privacy-preserving model splitting in the HSFL framework.
The performance evaluation and obtained experimental results are reported and analyzed in Section \ref{sec5}. Section \ref{sec6} concludes the paper.

\section{Related Work}\label{sec2}

Considerable research efforts have been devoted to enhancing FL and SL. We focus our review on related work about SFL frameworks, model decomposition in SFL, and privacy protection in SL/SFL. 

\subsection{Hybrid SL-FL Frameworks} 
Research on hybrid SL-FL has proposed a variety of SFL frameworks, e.g., in \cite{abedi2020fedsl, thapa2022splitfed, turina2020combining, liu2022energy, duan2022combined}, which enables model splitting in FL to lift the burden of full-model training on individual devices while introducing FL-like parallel training in SL to overcome the issue of sequential interaction between a group of clients and a single server.
For example, Thapa et al. \cite{thapa2022splitfed} proposed SplitFedv1 and SplitFedv2 which combine federated and split learning and introduce parallel training and aggregation for both client-side and server-side models in SL. Further, the SplitFedv3 \cite{gawali2021splitfedv3} aims to address the catastrophic forgetting issue in previous versions of SplitFed and SFLG \cite{gao2021evaluation_SFLG} clusters clients into groups for enabling various server-side models to deal with heterogeneous clients. In brief, the representative proposals of SFL mainly focus on i) how to disassemble the basic FL and SL into individual components, and ii) how to reassemble and organize them appropriately into an efficient SFL framework which satisfies the given requirements. %

However, the aforementioned SFL frameworks often assume a given split layer for the ML model and thus lack sufficient consideration of the significant impact of model splitting on the learning performance in an IoT environment.

\subsection{Deep Neural Network Decomposition in SFL}
Recently, a few approaches to decomposing a DNN model in hybrid SL-FL frameworks have been reported in the literature. The proposed approaches fall into two categories---model-specific static splitting and model-agnostic adaptive splitting. 

Representative works of the first category include \cite{park2021sflVisionTrans, 9785756,tian2022fedbert}, which decompose a model based on the features of specific types of DNNs thus lack applicability to general models. Approaches in the second category abstract a general model into a layer-composed ensemble and determine the optimal SP dynamically in each training round. 
For example, the FedAdapt \cite{wu2022fedadapt} framework employs Deep Reinforcement Learning (DRL) to adaptively adjust the SP for each client cluster to minimize the total training latency. 

Other works on adaptive model splitting take into account additional constraints. For example, FedSyL \cite{jiang2022fedsyl} and ARES \cite{samikwa2022ares} respectively consider privacy leakage and energy consumption in addition to minimizing training latency when deciding the model SP. FedSyL pre-trains a regression model to output the optimal SP and estimates the layer-wise privacy leakage by local-model parameter quantities. ARES experimentally measures the execution time needed for each layer to evaluate the latency cost of an SP during training. However, all these works require a laborious offline profiling phase to measure the computing and communication capabilities of the participating devices and thus are inefficient in an IoT environment. %

Unlike prior work, the HSFL framework proposed in this paper employs an efficient method for determining SPs to minimize training latency with a constraint of privacy leakage. The resource efficiency of this method makes it applicable to various resource-constrained IoT devices.

\subsection{Privacy Protection in SL and SFL} 
Smashed data in SL/SFL may reveal private information of the raw data as demonstrated in \cite{he2019model, liu2022clustering, pasquini2021unleashing}, where data reconstruction attacks recover the raw training data from the revealed information (e.g., the smashed data, the gradients, model parameters) during training, posing a severe privacy threat to SL/SFL. In \cite{pan2022exploring}, Pan {\sl et al.} performed the first analytic study on the security boundary of data reconstruction using gradients in centralized ML settings. And FedSyL \cite{jiang2022fedsyl} estimates the layer-wise privacy leakage using the client-side model size, which is heuristic and may lack effective demonstration in real privacy inference attacks. 

Although the impact of various SP selections on privacy leakage has been noticed in \cite{he2019model, pasquini2021unleashing}, no method for measuring privacy leakage against privacy inference attacks and guiding model decomposition is available yet. To this end, HSFL empirically evaluates the complex transformations on original data of different non-linear operations by using a neural network in the setting of data reconstruction attack.

\begin{figure}[!tbp]
\centerline{\includegraphics[width=9cm]{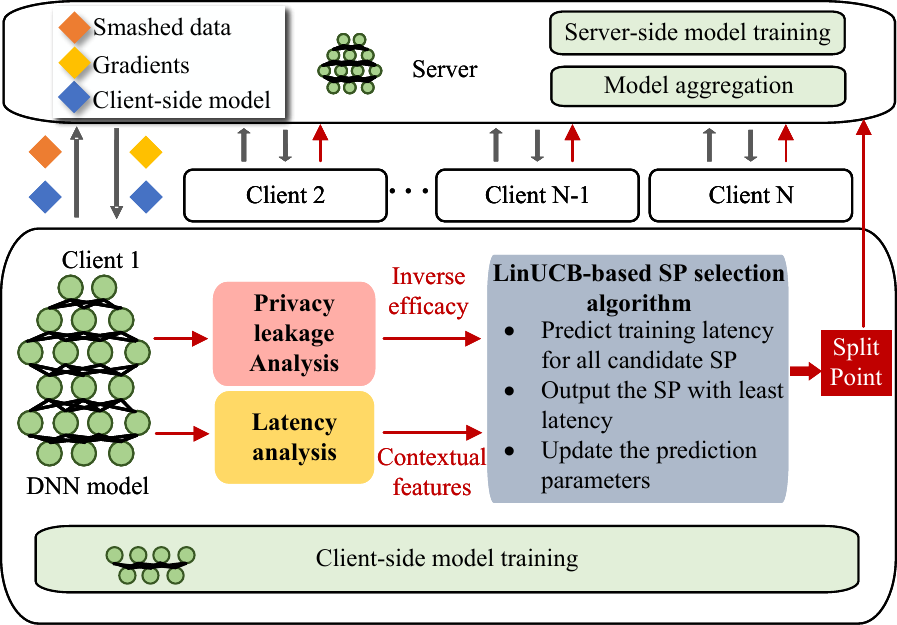}}
\caption{The centralized HSFL framework.}
\label{fig:hsfl-framework-single}
\end{figure}

\section{The HSFL Framework}\label{sec3}

In this section, we first give an overview of the centralized version of the proposed HSFL framework with a single server. Then, we extend HSFL to a decentralized structure consisting of multiple servers organized in two levels, which caters to the end-edge-cloud IoT architecture. After that, we model the layer-wise latency and privacy leakage respectively to formulate the SP selection problem. Finally, a LinUCB-based algorithm is proposed for solving this problem.

\subsection{Overview of Centralized HSFL}

We consider an IoT environment where a set of IoT devices/clients $C=\{c_1,c_2,\ldots,c_N\}$, connecting to a server $s$ on an edge node through a dynamic network to collaboratively train a Deep Neural Network (DNN) model $\omega$ to provide some intelligent services. Each client $c_i$ owns a private local dataset $D_i$ encompassing tuples of features and a label, with the data size denoted as $|D_i|$. The fundamental component of the DNN model is the “layer” whose meaning varies in different model configurations depending on the specific model split design. %
For simplicity without losing generality, we focus on the chain-type DNN models \cite{jiang2022fedsyl} like VGG5 \cite{simonyan2014very}, in which the layer can be a convolutional/pooling/fully connected layer. In the assumed scenario, all clients adopt the same constant minibatch size. The layer of the DNN model after which the part of the model is offloaded to $s$ is referred to as the SP $p\in\mathcal{P}=\{1,\ldots,P\}$, where $P$ is the total number of layers of the model. In the $r$-th training round, the client-side sub-model for the client $i$ is denoted as $\omega^c_{i,r}$ and its corresponding server-side sub-model is denoted as $\omega^s_{i,r}$.

Fig.~\ref{fig:hsfl-framework-single} illustrates the HSFL framework with one server. During each training round, each client selects an optimal SP and informs the server of the SP selection. Then, each client offloads the task of training the layers after the selected SP to the server. The collaborative model training and aggregation in HSFL follow the same procedure as that of SplitFedv1 \cite{thapa2022splitfed}. %

The SP selection scheme running on each client comprises three modules, namely (i) latency estimation module, (ii) privacy leakage estimation  module, and (iii) SP selection module. After each training round, the latency estimation module gathers the measurement of workloads and computation/communication capabilities of the client and updates its linear prediction model to estimate the next-round training latency. The privacy leakage module applies an inverse-network-based method to evaluate layer-wise privacy leakage for $\omega$ before the training. The SP selection module takes the output results from the former two modules as the input and solves the optimization problem to minimize training latency with a constraint on privacy leakage. %

\begin{algorithm}[!t]
\renewcommand{\algorithmicrequire}{\textbf{Input:}}
\renewcommand{\algorithmicensure}{\textbf{Output:}}
\caption{Training procedures of HSFL}
\label{alg:A}
\begin{algorithmic}
    \STATE Initialize full model parameters $\omega_1$ on edge server $s$
    \FOR{training round $r$ in $\{1,2,\cdots,R\}$}
    \STATE \underline{\textbf{Run on each client $c_i \in C$ in parallel:}}
        \STATE $p_{i,r}$ $\leftarrow$ LinUCB-based SP selection algorithm
            \STATE Send $p_{i,r}$ to edge server $s$
            \STATE Receive $\omega^c_{i,r}$ from $s$
            \STATE $\theta(x_i)$ $\leftarrow$ Forward propagation with features $x_i$ on $\omega^c_{i,r}$
            \STATE Send smashed data $\theta(x_i)$ to $s$
            \STATE Receive gradients $\theta'(x_i)$ from $s$
            \STATE Backpropagation with $\theta'(x_i)$ on $\omega^c_{i,r}$
            \STATE Update $\omega^c_{i,r+1}$
            \STATE Send $\omega^c_{i,r+1}$ to $s$ 
        \STATE
        \STATE \underline{\textbf{Run on edge server $s$:}}
        \STATE \underline{Run for each client $c_i$ in parallel using multi-threading:}
        \STATE Receive $p_{i,r}$ from client $c_i$
        \STATE Model splitting: $\omega^c_{i,r}$,$\omega^s_{i,r} \leftarrow \omega_i$
        \STATE Send $\omega^c_{i,r}$ to $c_i$
        \STATE Receive smashed data $\theta(x_i)$ from $c_i$
        \STATE $\hat{y}_i$ $\leftarrow$ Forward propagation with $\theta(x_i)$ on $\omega^s_{i,r}$ and calculates the loss
        \STATE Backpropagation with the loss on $\omega^c_{i,r}$ and calculates the gradients $\theta'(x_i)$
        \STATE Send gradients $\theta'(x_i)$ to $c_i$
        \STATE Update $\omega^s_{i,r+1}$
        \STATE Receive $\omega^c_{i,r+1}$ from $c_i$
        \STATE Model concatenation: $\omega_{i,r+1} \gets \omega^c_{i,r+1} + \omega^s_{i,r+1}$
        \STATE \underline{End multi-threading}
        \STATE $\omega_{r+1}$ $\leftarrow$ Aggregates $\omega_{i,r+1}$ using FedAvg \cite{mcmahan2017communication}
        
    \ENDFOR

{\STATE  \bf  Output $\omega_R$}

 	\end{algorithmic}
 \end{algorithm}
 
The HSFL training workflow is similar to that of SplitFedv1 \cite{thapa2022splitfed}, except for the adaptively adjusted SP configurations on individual clients. As elaborated in Algorithm \ref{alg:A}, there are total $R$ training rounds, each containing a local training stage and a model aggregation stage. In the $r$-th round of training on each client $c_i$, given a model $\omega$, the client launches the LinUCB-based SP selection algorithm to get the SP $p_{i,r}$. Then, as in SplitFedv1, %
$c_i$ feeds the local training data $x_i$ to %
the client-side model $\omega_{i,r}^c$ to get the smashed data $\theta_{i,r}(x_i)$ that are transmitted along with the label $y_i$ to the server, which completes the forward propagation with server-side model $\omega_{i,r}^s$. Then, the server computes the loss, carries out the server-side backpropagation, updates its parameters, and sends the gradients ${\theta^\prime}_{i,r}(x_i)$ to $c_{i}$. Afterward, $c_i$ finishes the client-side backpropagation process and updates its parameters. After one local training epoch, $s$ concatenates each pair of client/server-side models and runs the FedAvg algorithm \cite{mcmahan2017communication} to aggregate all the concatenated models into a global model. Then the server splits the global model to get an updated client-side model for each client, which will be sent back to clients for the next round of training. It is worth noting that if the SP selection on a client is the last layer of $\omega$, (i.e., $p_{i,r}=P$), then the current round of training on this client essentially becomes FL conducting local training on $D_i$ using $\omega$ without intermediate data interaction with $s$. Therefore, the HSFL framework offers a flexible mechanism that allows an adaptive combination of FL and SL on individual clients.   

\subsection{Decentralized HSFL Framework for Large-Scale Scenarios}
\begin{figure}[tbp]
\centerline{\includegraphics[width=9cm]{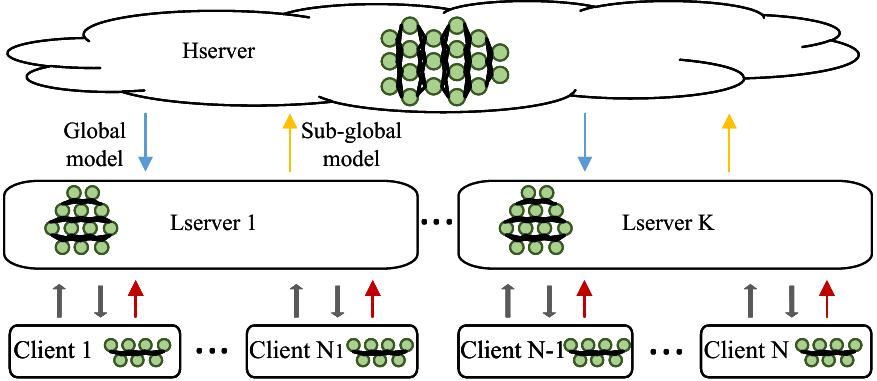}}
\caption{The decentralized HSFL framework.}
\label{fig:hsfl-framework-hierarchical}
\end{figure}

\begin{figure*}[!t]
   \centering
       \begin{minipage}[c]{0.27\textwidth}
         \centering
         \includegraphics[width=4.3cm]{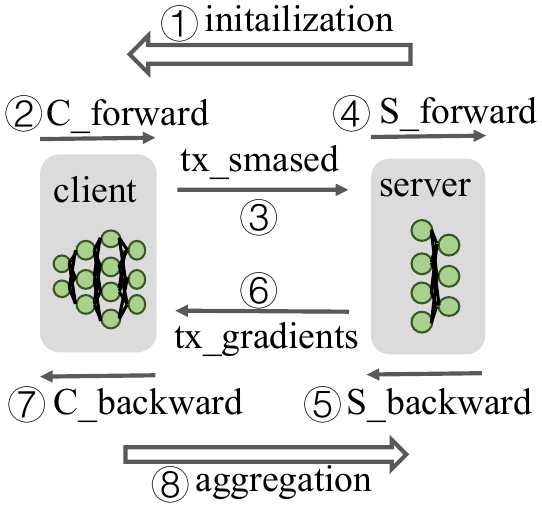}
        \caption{Latency decomposition}
        \label{fig:latency_decomposition_illustration}
       \end{minipage}%
        \begin{minipage}[c]{0.73\textwidth}
        \centering
            \includegraphics[width=6cm]{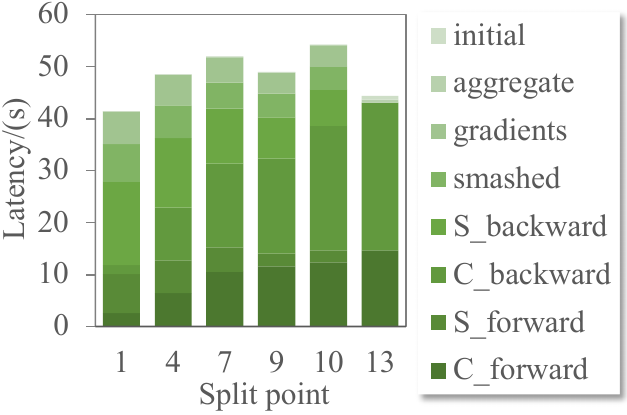}
            \includegraphics[width=6cm]{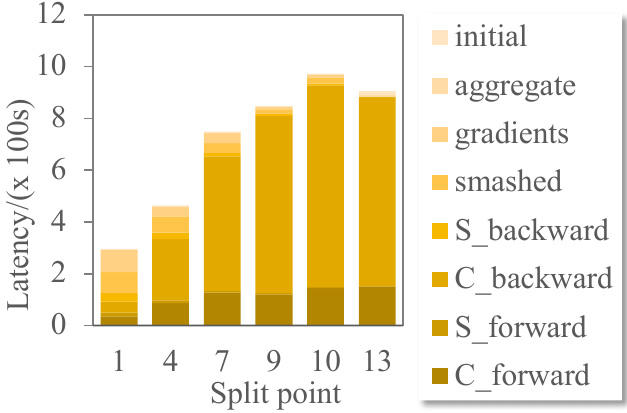}
            \caption{Layer-wise latency for VGG9 on fast devices (left) and slow devices (right)}
            \label{fig:latency_decomposition_exp2}
        \end{minipage}
\end{figure*}

In the centralized HSFL framework, a single server is responsible for performing the model training tasks offloaded from all client devices, which consumes a tremendous amount of computational resources. The HSFL server could be hosted on either an edge node or a cloud data center. When the server is on an edge node, which often has limited computing capabilities in an IoT environment, the centralized design may limit the scalability of the HSFL framework for supporting intelligence service provisioning in large-scale scenarios. On the other hand, when the server is deployed on the cloud, then data communications between the server and all clients not only consume more network bandwidth but also introduce additional training latency, which eventually also limits system scalability.

In order to overcome these challenges for enhancing SFL performance in large-scale IoT scenarios, we extend the HSFL framework to a decentralized version with a hierarchical structure, as shown in Fig.~\ref{fig:hsfl-framework-hierarchical}. The decentralized HSFL framework consists of three layers---the High-level server (Hserver) coordinating multiple Low-level servers (Lservers) each of which works with a group of clients---thus matching the cloud data center, edge nodes, and end devices respectively in the IoT architecture. First, the Hserver assigns clients to the Lservers based on their available computing resources %
Then, each Lserver and its associated group of clients form a centralized HSFL framework as described above and get an aggregated sub-global model at the end of each training round. Finally, the Hserver collects all sub-global models and performs FedAvg \cite{mcmahan2017communication} on them to get a global model.
This end-edge-cloud architecture reduces the backhaul traffic overheads tremendously and improve the system scalability at the same time compared with centralized HSFL.

\subsection{Layer-wise Latency Modeling}

In the HSFL framework, the total latency of each round of training is composed of eight main parts (as illustrated in Fig.~\ref{fig:latency_decomposition_illustration} \circled{1} client-side model initialization latency $initial$, \circled{2} client-side model forward propagation latency $C\_forward$, \circled{3} smashed data transmission latency $tx\_samshed$, \circled{4} server-side model forward propagation latency $S\_forward$, \circled{5} server-side model backpropagation latency $S\_backward$, \circled{6} gradients transmission latency $tx\_gradients$, \circled{7} client-side model backpropagation latency $C\_backward$, and \circled{8} client-side model transmission latency in aggregation $aggregation$. Among these parts, \circled{2} \circled{7} and \circled{4} \circled{5} represent the computation latency respectively on the client side and server side, which can be denoted as $T_{i,r}^{comp,c}$ and $T_{i,r}^{comp,s}$ for client $c_i$ in the $r$-th training round. The other latency parts fall into the communication latency denoted as $T_{i,r}^{comm}$. When the SP $p_{i,r}$ of client $c_i$ in round $r$ is set to the last layer $P$, the client-side model $\omega_{i,r}^c$ is the whole model $\omega$, with latency \circled{3} \circled{4} \circled{5} \circled{6} being zero. In summary, the total latency of the $r$-th training round for client $c_i$ with SP $p_{i,r}$ is expressed as:
\begin{equation}
T_{i,r}=T_{i,r}^{comp,c}+T_{i,r}^{comp,s}+T_{i,r}^{comm}.
\end{equation}

The computation latency $T_{i,r}^{comp,c}+T_{i,r}^{comp,s}$ is determined by the computing capability of $c_i$ and $s$, which vary with system implementations and resource allocation on the devices, and also by the computing workload, which depends on the data size, the batch size, and the model complexity quantified by the number of Multiply-Accumulate Operations (MAC) in the model. The communication latency $T_{i,r}^{comm}$ is impacted by multiple factors, including the available bandwidth $B_{i,r}$ between $c_i$ and $s$, the training data size $|D_i|$, the smashed data size, the gradients size, and the client-side model size.

To further identify the relationship between the latency and its determinants, we conducted layer-wise latency analysis on a platform with different configurations for VGG9 \cite{simonyan2014very}.
Fig.~\ref{fig:latency_decomposition_exp2} shows the latency with different split point selections on fast and slow devices. As we can see, training latency on two devices appeared different distributions, but both can be minimized by splitting the model at the first layer.
A smaller SP leaves less computing workloads on the client thus resulting in shorter computation latency. In contrast, the communication load (i.e., size of smashed data) is mainly determined by the model structure (e.g., split the VGG9 model at layer-4 generates the least smashed data). 

However, some of the above impact factors for training latency are either fixed for a given model $\omega$ and data set $D_i$ or related to the state of the computing platform, which is hard to capture in time due to lack of knowledge of the platform configuration or the varying computation workloads generated by third-party processes \cite{samikwa2022ares}. 
Therefore, in order to capture the relationship between SP selection and the computation/communication loads, we choose to construct contextual features of SP $p_{i,r}$ for client $c_i$ in training round $r$ as:
\begin{equation}
\boldsymbol{f}_{i,r}=(m_{i,r}^c,{|\theta}_{i,r}(x)|),
\end{equation}
where $m_{i,r}^c$ is the MAC units in the client-side model that reveals the computation workload %
and ${|\theta}_{i,r}(x)|$ is the smashed data size that reflects the communication workload.

\begin{figure*}[!t]
   \centering
       \begin{minipage}[c]{0.4\textwidth}
         \centering
         \includegraphics[width=6cm]{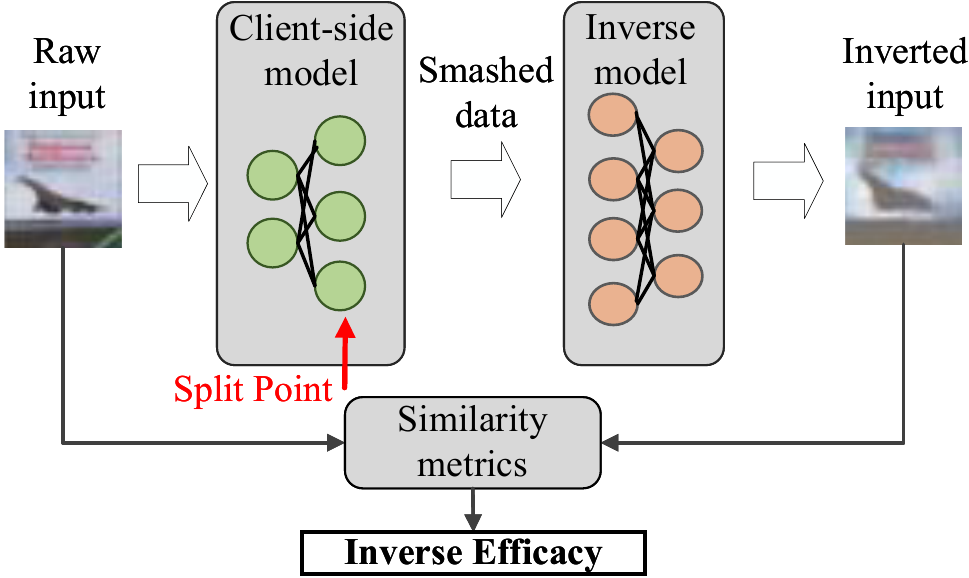}
        \caption{Process of inverse-model based method}
        \label{fig:inverse-efficacy-illustration}
       \end{minipage}%
        \begin{minipage}[c]{0.6\textwidth}
        \centering
            \includegraphics[width=5cm]{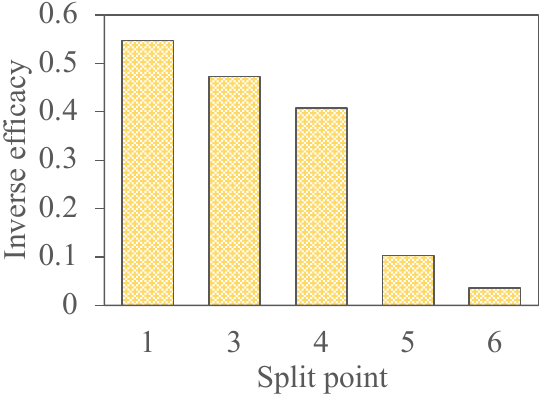}
            \includegraphics[width=5cm]{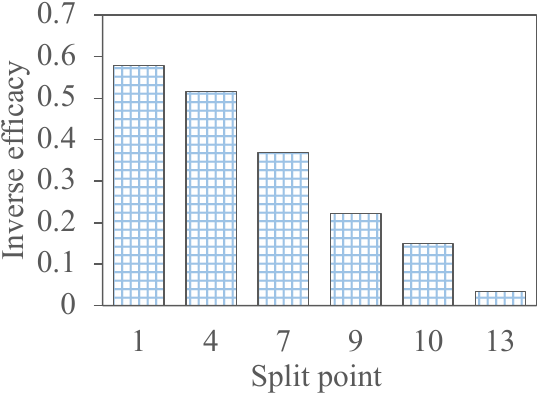}
            \caption{Inverse efficacy for VGG5 (left) and VGG9 (right)}
            \label{fig:exp-privacy2}
        \end{minipage}
\end{figure*}

Due to the linear dependency of latency on $m_{i,r}^c$ and ${|\theta}_{i,r}(x)|$, we adopt a linear model for latency prediction, which is simpler compared with other models (e.g., neural networks) thus requiring less resource on IoT devices while on the other hand still achieves good prediction accuracy as validated by experiments in \cite{zhang2021autodidactic}. In this regard, we model the latency for client $c_i$ in the $r$-th round training as
\begin{equation}
T_{i,r}=\boldsymbol{k}_{i,r}^\top\ \boldsymbol{f}_{i,r}\ ,
\end{equation}
where the linear coefficient $\boldsymbol{k}_{i,r}$ is to be learned and updated via online learning to capture the effects of those unknown influencing factors (e.g., the bandwidth and the computation capability) on training latency.

\subsection{Layer-wise Privacy Modeling}

To train a DNN with an expected function (e.g., image classification), each layer has to learn from the input data and output the encoded representations/smashed data which can be exploited by adversaries for privacy information inference. Pasquini {\sl et al.}\cite{pasquini2021unleashing} demonstrated that the privacy protection achieved by SL is a form of "security through obscurity" which is not enough 
and neural networks are predisposed to be inverted. Unfortunately, privacy has not been sufficiently considered when selecting an optimal SP in SL/SFL systems \cite{he2019model}. 

Due to the weak interpretability of existing SL attacks, there is little known on how a privacy inference attack on smashed data is feasible therefore lacks a metric for measuring the risk of privacy leakage. In this work, we focus on deriving a privacy leakage measurement for data reconstruction attacks (DRA) on SL, where the adversaries' goal is to reconstruct raw input data from the smashed data outputted by the client-side model. DRAs are chosen because it imposes a stronger threat to training data privacy than other inference attacks (e.g., membership inference and attribute inference) \cite{pan2022exploring}.

We designed a metric called inverse efficacy for estimating the risk of privacy leakage caused by the model splitting at a given SP. Fig.~\ref{fig:inverse-efficacy-illustration} depicts an illustration of the process for computing inverse efficacy, in which we adopt the inverse-model method proposed in \cite{he2019model} to learn the information contained in smashed data about the raw input. The inverse model aims at reconstructing the raw input data by generating an estimation of the input (the inverted input). We use the measurement of similarity between the inverted input and the raw input as the inverse efficacy of the split point $p$.

The inverse network is the approximated inverse function, denoted as $\theta_p^{-1}(\cdot)$, of the client-side model $\theta_p(\cdot)$ with SP=$p$. Specifically, for each training sample $x$ in the client's dataset $D$, the inverse network takes the smashed data $\theta_p(x)$ as the input and generates $\tilde{x}$ as the output, and $\tilde{x}$ is the inverted data forged by the inverse function $\theta_p^{-1}$; that is,
\begin{equation}
{\tilde{x}=\theta}_p^{-1}{(\theta}_p(x)).
\end{equation}

The specific similarity metrics can be designed according to the task and dataset the DNN model is used for. For example, for the image classification task, we adopt the Structural Similarity Index (SSIM) to quantify the similarity between raw input and inverted input (i.e., the inverse efficacy), which exhibits how much information can be extracted/inverted from the smashed data using the inverse model. 

The process of estimating the inverse efficacy for an SP $p$ includes (1) training the inverse network for the client-side sub-model up to the layer $p$ and then (2) inversing the smashed data and computing the average SSIM for the training dataset $D$, which gives the inverse efficacy $PrivLeak(p)$ as
\begin{equation}
PrivLeak(p)=\frac{\sum_{x\in D}SSIM(\tilde{x},x)} {|D|}.
\end{equation}

Fig.~\ref{fig:exp-privacy2} shows the inverse efficacy for VGG5 \cite{simonyan2014very} and VGG9 \cite{simonyan2014very}. It can be seen that a deeper (having more layers in) client-side model makes it harder to recover information from smashed data, and the Fully-Connected (FCN) layers (i.e., the layers 5-6 in VGG5 and the layers 11-13 in VGG9) significantly increase the difficulty to invert images. The rationale behind this observation is that the relationship between input and output is getting more complex as the layer goes deeper. Besides, the flattening operations of FCN mix up the output of the previous layer, which introduces greater difficulty to data inverse than doing that after local operations in convolutional layers \cite{he2019model}. In HSFL, given a user-defined tolerance level $L$ for privacy leakage risk, the SP selection should only choose a layer whose inverse efficacy is less than $L$. %

\subsection{Problem Formulation and Transformation}

The main goal of HSFL is to select an optimal SP in SFL frameworks for IoT services to minimize the training latency 
under the constraint of privacy leakage. The formulation of this problem is:
\begin{align}
    &\min_{p\in\mathcal{P}}\quad T_{i,r} \label{eq:latency-obj}\\
    s.t.\quad&1\le p \le P \tag{6a} \label{eq:sp-con}\\
    &PrivLeak(p)\le L_i \tag{6b} \label{eq:pl-con}\ ,
\end{align}
where \eqref{eq:latency-obj} denotes the completion latency for client $c_i$ in training round $r$. \eqref{eq:sp-con} gives the constraint of the SP, which is restricted to be one of the layers of the DNN model. Privacy is preserved by \eqref{eq:pl-con}, which bounds the privacy leakage within a user-defined level $L_i$.

The problem of SP selection in HSFL can be naturally modeled as a Multi-armed Bandit (MAB) problem with context information, which is also called contextual bandit or associative reinforcement learning. Formally, in a $n$-armed contextual bandit problem including discrete rounds $r=1,2,3,\ldots,R$:
\begin{itemize}
\item There are $n$ different arms/actions $a\in\mathcal{A}$ together with their feature vectors $\boldsymbol{f}\in\mathcal{F}$ which reveal information about $a$, where $|\mathcal{A}|=n$.
\item A choice $a_r$ among $\mathcal{A}$ whose feature vector is $\boldsymbol{f}_r$ should be made. After that, a gain/payoff/reward $g_r$ will be received whose expectation depends on the chosen $a_r$.
\end{itemize}

The objective of the algorithm solving the contextual bandit problem is to maximize the expected reward $\sum_{r=1}^{R}g_r$ over $R$ rounds by repeatedly choosing an arm in each round based on observations $(\boldsymbol{f}_r,a_r,g_r)$ of previous rounds and the features of all arms.

In the context of HSFL, in each training round $r$, we may view the SP $p_r\in\mathcal{A}\subseteq \mathcal{P}$ as an arm and the affiliated contextual features $\boldsymbol{f}^{p}_r\in\mathcal{F}$ as the feature vector for $p_r$, where $\mathcal{A}=\{p\ \vert\ PrivLeak(p)\le L_i\}$.
When an SP $p_r$ is selected for client $c_{i}$, the gain of $c_i$ with $p$ in round $r$ is defined as the negative number of training latency $T_{i,r}$ for $c_i$. Note that, the arm set $\mathcal{A}$ and the feature vectors set $\mathcal{F}$ remain unchanged for all rounds and all clients. To this end, the objective of our algorithm that solves this contextual MAB problem is equivalent to maximizing the total expected gains
by sequential SP selection based on previous observations $(p_{j},\boldsymbol{f}_{p_{j}},g_{j}), j\in\{1,2,\cdots,r-1\}$, which is formally defined as finding the $SP$ $p_r$ for each round $r$ to minimize the total training latency:
\begin{align}
    \min_{p_r\in\mathcal{A}}\quad G(R)=\sum_{r=1}^{R}T_{i,r}\ .
\end{align}

\subsection{The SP Selection Algorithm}
\begin{algorithm}[tpb]
\renewcommand{\algorithmicrequire}{\textbf{Input:}}
\renewcommand{\algorithmicensure}{\textbf{Output:}}

 	\caption{LinUCB-based SP selection algorithm}
 	\label{alg:B}
 	\begin{algorithmic}

 		\REQUIRE~~\\ $\mathcal{F[P]}$ (the feature vectors matrix for network $\omega$),\\ $L$ (the user-defined privacy leakage constraints).
   
 		\ENSURE~~\\ $SP[N][R]$ (the split point matrix for $N$ clients in $R$ training rounds)
            \STATE \underline{Run on all clients (client $c_i \in \{c_1,c_2,\ldots,c_N\}$) in parallel:}
 		\STATE Initialize $\boldsymbol{A}_{i,1}=\beta \boldsymbol{I}_d$, $\boldsymbol{b}_{i,1}=\mathbf{0}$, $SP[N][R]=\{0\}$;

            \FOR{ training rounds $r$ \textbf{in} $\{1,2,\dots,R\}$}
                \STATE ${\hat{\boldsymbol{k}}}_{i,r}\gets \boldsymbol{A}_{i,r}^{-1}\boldsymbol{b}_{i,r}$
                \FOR{ split point $j$ \textbf{in} $\mathcal{A}=\{p\ \vert\ PrivLeak(p)\le L_i\}$}
                    \STATE $\hat{T}_j = {\hat{\boldsymbol{k}}}_{i,r}^\top\ \boldsymbol{f}_{i,r}-\alpha\sqrt{\boldsymbol{f}_{i,r}^\top\boldsymbol{A}_{i,r}^{-1}\boldsymbol{f}_{i,r}}$
                \ENDFOR
                \STATE $p_{i,r}=argmin_{j}\quad\hat{T}_j$
                \STATE $SP[i][r]=p_{i,r}$
                \STATE Observe real training latency $T_{i,r}$
                \STATE $\boldsymbol{A}_{i,r+1}\ \gets\ \boldsymbol{A}_{i,r}\ + \ \boldsymbol{f}_{i,r}\boldsymbol{f}_{i,r}^\top$ 
                \STATE $\boldsymbol{b}_{i,r+1}\ \gets\boldsymbol{b}_{i,r}+\ T_{i,r}\boldsymbol{f}_{i,r}$
            \ENDFOR
 		{\RETURN $SP$}

 	\end{algorithmic}
 \end{algorithm}
HSFL adopts LinUCB \cite{li2010contextual}, an online MAB algorithm to select the SP for each client in every round. The key idea of LinUCB is to use a linear model to estimate the gains of each action.
Specifically, in HSFL, it assumes the expected training latency $T_{i,r}$ for client $c_i$ in round $r$ is linear in its $d$-dimensional feature vector $\boldsymbol{f}_{i,r}$ with unknown coefficient ${\hat{k}}_{i,r}=\boldsymbol{A}_{i,r}^{-1}\boldsymbol{b}_{i,r}$, where $\boldsymbol{A}_{i,r}^{-1}$ and $\boldsymbol{b}_{i,r}$ are two auxiliary variables. Then, the SP $p_{i,r}$ to be selected is:
\begin{equation}
p_{i,r}=argmin_{p\in\mathcal{P}}\quad{\hat{\boldsymbol{k}}}_{i,r}^\top\ \boldsymbol{f}_{i,r}-\alpha\sqrt{\boldsymbol{f}_{i,r}^\top\boldsymbol{A}_{i,r}^{-1}\boldsymbol{f}_{i,r}}\ ,
\end{equation}
where the first term in the function, $\hat{\boldsymbol{k}}_{i,r}^\top\ \boldsymbol{f}_{i,r}$ is the estimation of $T_{i,r}$, and the second term $\alpha\sqrt{\boldsymbol{f}_{i,r}^\top\boldsymbol{A}_{i,r}^{-1}\boldsymbol{f}_{i,r}}$ is a measure of the uncertainty of variance (i.e., the confidence interval) in the estimate of $T_{i,r}$. 

A larger confidence interval means a larger uncertainty degree of prediction.
We view the prediction results optimistically, in which, the arm/SP with the lowest lower confidence bound is chosen. The basic idea here is choosing the SP that has the best chance to minimize the latency even with a higher level of uncertainty (a larger confidence interval). %

After the one-round training is completed, the true latency $T_{i,r}$ is observed, and we can update $\boldsymbol{A}$ and $\boldsymbol{b}$ to be ready for next latency prediction:
\begin{equation}
\begin{aligned}
\boldsymbol{A}_{i,r+1}\ &\gets\ \boldsymbol{A}_{i,r}\ +\ \boldsymbol{f}_{i,r}\boldsymbol{f}_{i,r}^\top \\
\boldsymbol{b}_{i,r+1}\ &\gets\boldsymbol{b}_{i,r}+\ T_{i,r}\boldsymbol{f}_{i,r}\ .
\end{aligned}
\end{equation}

Algorithm \ref{alg:B} gives a detailed description of the entire LinUCB-based SP selection algorithm. This online algorithm is conducted by each client and needs iterative interactions with the collaborative training process. At the beginning, $\boldsymbol{A}_{i,1}$ is initialized by $\beta \boldsymbol{I}_d$, a randomly initialized diagonal matrix, while all elements of $\boldsymbol{b}_{i,1}$ and $SP[N][R]$ is filled with $0$. Then, in each training round $r$, each client $c_i$ predicts its training latency $\hat{T}_j$ for all split point $j \in \mathcal{A}$, and chooses the $j$ with least $\hat{T}_j$ as the split point for round $r$. After completing the collaborative training round, $c_i$ updates ${A}_{i,r+1}$ and $\boldsymbol{b}_{i,r+1}$ using the observed $T_{i,r}$.

\section{Performance Evaluation}\label{sec5}

This section presents an evaluation of the HSFL framework's performance through experiments on a lab-based IoT testbed and a High-Performance Computing (HPC)-based simulation platform. Our goal is to showcase HSFL's superiority over benchmark methods in terms of training latency, efficiency, scalability, and privacy protection.

\subsection{Experimental Setup}
\begin{figure}[!tbp]
\centerline{\includegraphics[width=7cm]{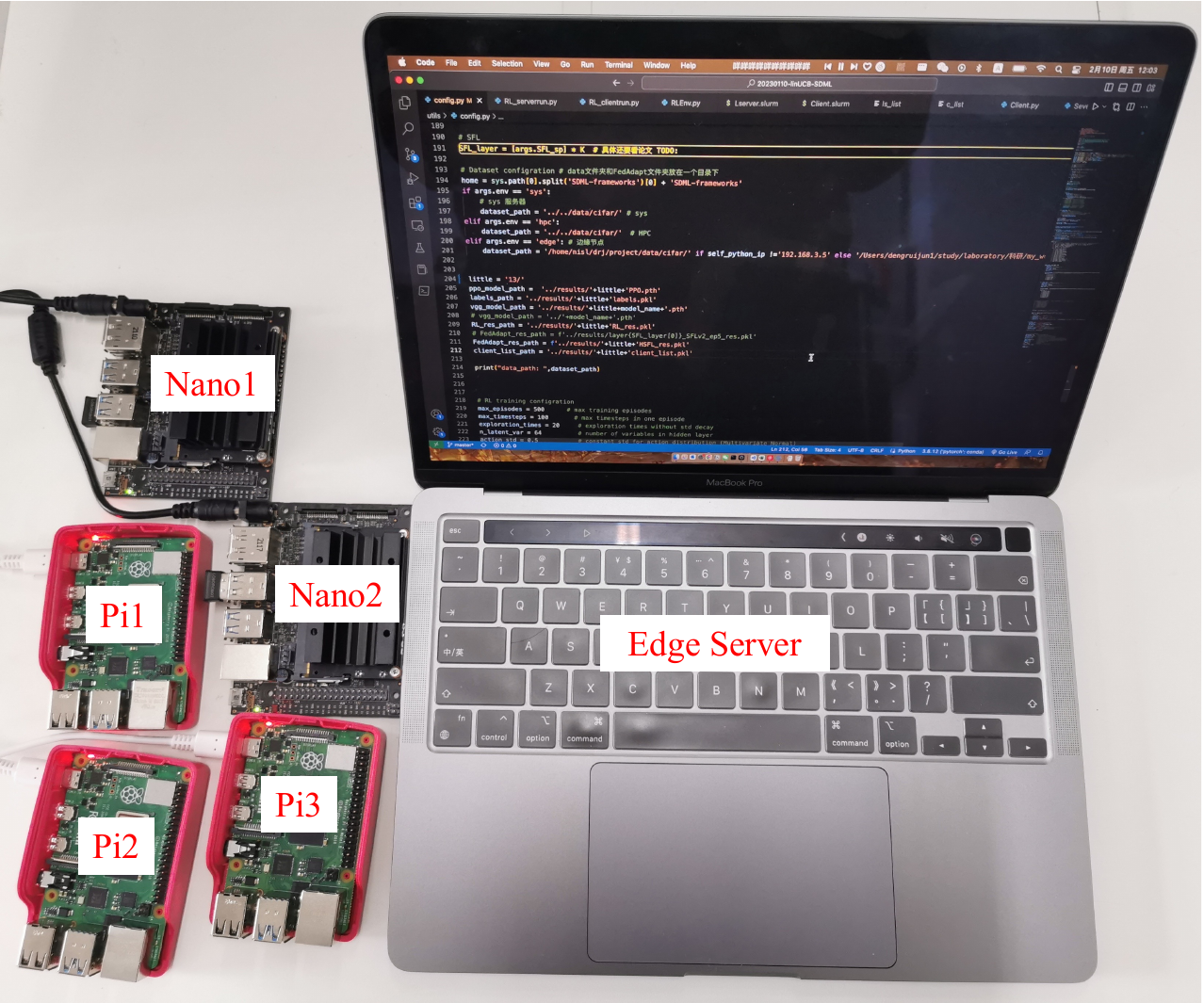}}
\caption{Lab-based real testbed.}
\label{fig:edge_diveces}
\end{figure}

\textbf{Lab-based real testbed.} A lab-based testbed is used for providing a real collaborative training environment based on IoT devices with constrained computing power, on which the efficient SP selection of HSFL for reducing training latency is validated. 
As shown in Fig.~\ref{fig:edge_diveces}, the testbed consists of three groups of devices: i) three Raspberry Pi 4 Model B with one quad-core CPU and 4G memory, 
which are denoted as Pi1, Pi2, and Pi3; ii) two Jetson Nano with one quad-core CPU, one 128-core GPU and 4G memory, 
which are denoted as Nano1 and Nano2; and iii) a laptop (the Edge Server) with an 8-core Apple M2 chip and 16G memory. 
Cuda is only available for two Nanos. We use Pytorch to implement our framework. The IoT devices (Pis and Nanos) can enable efficient practical DNN applications such as home robots, intelligent gateways, and Network Video Recorders (NVRs). In our setup, the IoT devices communicate with the server through the wireless network with an average bandwidth from 5 Mbps to 50 Mbps.

\textbf{HPC platform.} We used up to 50 clients to perform our experiments on the HPC platform for assessing the scalability, privacy protection, and convergence of HSFL. 
We request the following resources for different participants via slurm platform: i) for each client, 4-core CPU and 4GB memory, one computing node with at most eight tasks per node, and ii) for each server,
one 32-core CPU and one GPU, 90G memory, computing node with at most one task per node. All nodes are interconnected through an Infiniband network.

\begin{table}[!t]
\renewcommand{\arraystretch}{1.3}
    \centering
    \caption{Architectures of Networks Used for Evaluating HSFL}
    \label{tab:networks}
    \begin{tabular}{c|c}
        \hline
        \bfseries Networks& \bfseries Architectures\\
        \hline\hline
        \multirow{2}{*}{VGG5}& C32-MP(SP1)-C64-MP(SP2)-\\
        & C64-(SP3)-FC128(SP4)-FC10(SP5)\\
        \hline
        \multirow{2}{*}{VGG9}& C64-MP(SP1)-C64-C128-MP(SP2)-C128-C256-MP(SP3)-\\
        & C256-MP(SP4)-C256(SP5)-FC4096-FC4096-FC10(SP6)\\
        \hline
    \end{tabular}
\end{table}

\textbf{Models and Datasets.}
 Table \ref{tab:networks} presents two CNN models used in our experiments, VGG5 \cite{simonyan2014very} and VGG9 \cite{simonyan2014very}, which respectively have 7 and 14 critical layers as shown in the table. In HSFL, we select 5 SP candidates for VGG5 and 6 SP candidates for VGG9, which are marked by ``SPx'' in brackets. The dataset of our experiments is standard 10-classes CIFAR10 \cite{krizhevsky2009cifar10}, which has 50000 images for training and 10000 for testing. 

\textbf{Benchmarks.}
We denoted the single-layer HSFL as HSFL and the hierarchical HSFL as HSFL(hier) hereinafter and compared our framework with:
\begin{itemize}
\item \underline{Vanilla FL} \cite{mcmahan2017communication}. In vanilla FL, all clients host the entire DNN model during the whole training process.
\item \underline{SplitFedv1} \cite{thapa2022splitfed}. For SplitFedv1 with static model decomposition, we split the network using OP4 for VGG5 and OP2 for VGG9 on lab-based testbed. The serial SplitFedv2 ran slower than SplitFedv1 on our configurations, so we did not compare with it.
\item \underline{FedAdapt} \cite{wu2022fedadapt}. FedAdapt with DRL agent--assisted adaptive SP selection determines different SPs for different client groups. 
FedAdapt trains a Reinforcement Learning (RL) agent offline using reduced batches first to learn the optimal SP, which will then be deployed on the server during the true training process to output SPs for all client groups. 
The RL agent outputs the remaining proportion of computation on each device after offloading (given by a value between 0 and 1), which is then transformed into an SP selection for model splitting.
We set the number of groups to 3 for the lab-based testbed. For the HPC platform, we used different numbers of groups for various system scales.
\end{itemize}

\subsection{Experiment Results}

\begin{figure}[!tbp]
\centerline{\includegraphics[width=7cm]{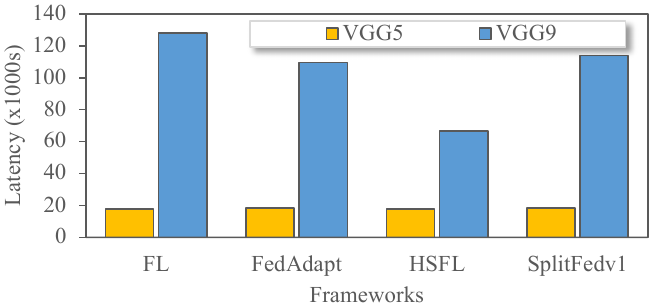}}
\caption{Comparison of latency among four frameworks.}
\label{fig:exp-latency}
\end{figure}

\textbf{Latency and efficiency evaluation.} To demonstrate the superiority of HSFL in latency reduction, we first compared the total training latency over 100 rounds on VGG5 and VGG9 (see Fig.~\ref{fig:exp-latency}) on the lab-based testbed.

\begin{figure}[!htpb]
\centering
\subfloat[SP for VGG9 (FedAdapt)]{\includegraphics[width=4cm]{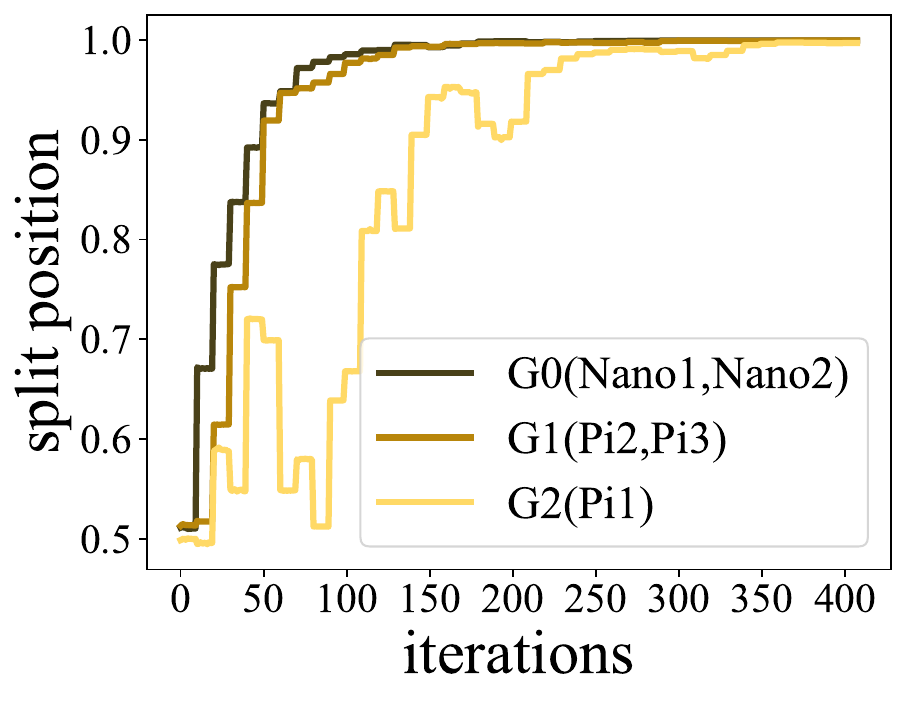}
\label{fig:exp-latency3}}
\hfil
\subfloat[SP for VGG9 (HSFL)]{\includegraphics[width=4cm]{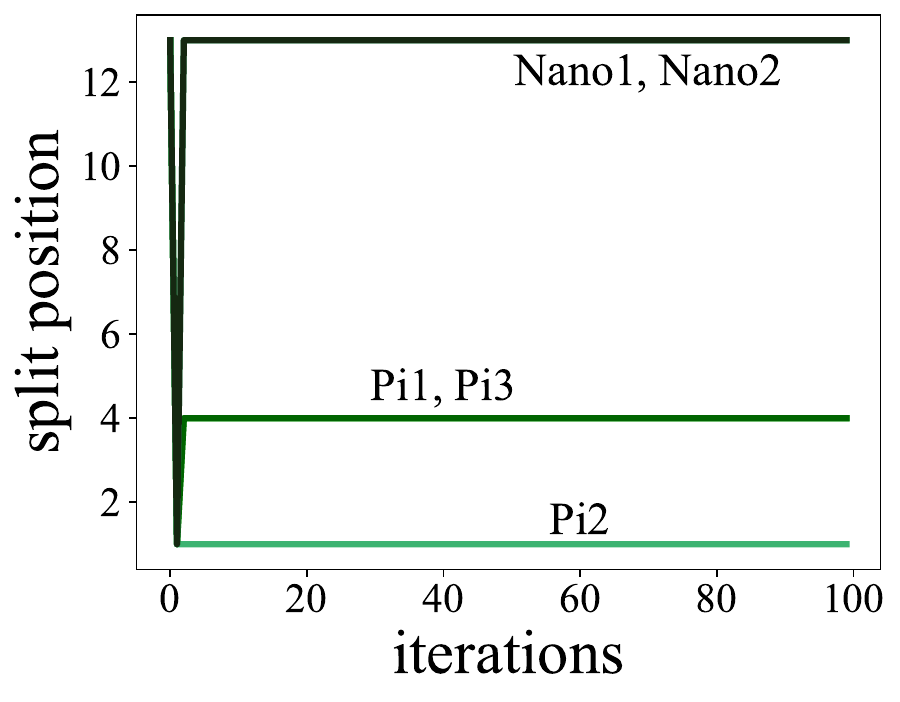}
\label{fig:exp-latency4}}
\caption{Comparison of efficiency among three frameworks.}
\end{figure}
We observed that the latency of the four frameworks on VGG5 is close, while 
HSFL has shorter latency than the others on VGG9. This is because VGG5 has low computation complexity therefore on-device/vanilla FL for all devices is the optimal choice, which is chosen by both HSFL and FedAdapt in most rounds. Also, the static SP4 for SplitFedv1 is similar to the optimal choice in terms of communication and computation overheads. In contrast, VGG9 training has higher computation complexity; therefore, the training latency is substantially reduced through offloading, which surpasses the extra smashed data communication overheads.
The better latency performance of HSFL indicates that HSFL is more effective in choosing the optimal SP for minimizing total training latency compared with FedAdapt and SplitFedv1.
Overall, the experiment results demonstrated that the proposed HSFL has the shortest training latency for a complex model (VGG9) and comparable latency as FL (and shorter latency than FedAdapt) for simple model (VGG5) training. 

Next, we compared the SP searching efficiency of HSFL and FedAdapt. Fig.~\ref{fig:exp-latency3} plots FedAdapt SP selection results (given as the proportion of computation remained on the client device after offloading, which can be transferred into model splitting) in different training rounds. Fig.~\ref{fig:exp-latency4} shows the SPs selected by HSFL for different training rounds. Specifically, the RL agent of FedAdapt takes over 250 rounds to gradually learn the optimal SP while LinUCB in HSFL takes no more than 2 rounds to find the optimal SP in the current environment. This divergence indicates that the simple linear model employed by HSFL is more efficient in finding the optimal SP than the data-hungry and large-parameter neural network model used by FedAdapt. 

\begin{figure}[tpb]
       \centering
         \includegraphics[width=8.cm]{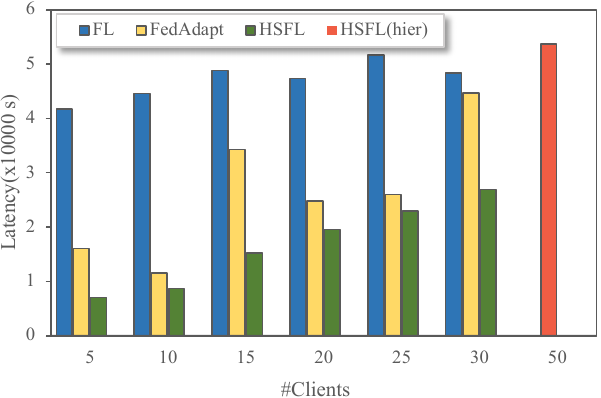}
        \caption{Comparison of scalability of four frameworks.}
        \label{fig:scalability-exp1}
\end{figure}

\textbf{Scalability evaluation}. 
To evaluate the scalability of HSFL, we conducted simulation experiments on the HPC platform with different numbers of clients, as given in Table \ref{tab:sp-selection}. 
All the clients have the same data size (10000 samples) in each trial, which is randomly sampled from 50000 training samples. Fig.~\ref{fig:scalability-exp1} shows the obtained latency results of HSFL, HSFL(hier), FedAdapt, and FL with an increasing number of clients. HSFL and FedAdapt are SplitFedv1 with dynamic SP selection, so we did not compare to SplitFedv1 on scalability here.
We can see from this figure that HSFL has the shortest training latency with all the configurations (the number of clients and groups). Therefore, the results in Fig.~\ref{fig:scalability-exp1} demonstrated that HSFL is effective in finding the optimal SPs with an increasing number of clients and thus maintains its superiority in latency performance as the system scales up. We observed fluctuation of FedAdapt's latency with varying client numbers, which we think is due to its sensitivity to changes in the numbers of client groups. We also found that only the decentralized HSFL(hier) structure worked in the experiment with 50 clients while the single central server of FL and FedAdapt failed to handle more than 30 clients in the simulation. This once again verified the advantage of the decentralized HSFL framework is more suitable for a large-scale IoT environment.

\begin{table}[!t]
\renewcommand{\arraystretch}{1.3}
\caption{SP Selection Efficiency for Varying Number of Clients on VGG9}
\label{tab:sp-selection}
\centering
\begin{tabular}{c|c|c|c}
\hline
\bfseries Frameworks & \bfseries \#Clients & \bfseries \#Groups & \bfseries \#Rounds \\
\hline\hline
\multirow{6}{*}{HSFL} & 5 & - & 1 \\
& 10 & - & 1 \\
& 15 & - & 1 \\
& 20 & - & 1 \\
& 25 & - & 1 \\
& 30 & - & 1 \\
\hline
\multirow{6}{*}{FedAdapt}& 5 & 3 & 480 \\
& 10 & 3 & 500 \\
& 15 & 3 & 500 \\
& 20 & 4 & over 800 \\
& 25 & 5 & 500 \\
& 30 & 6 & over 1000 \\
\hline
\end{tabular}
\end{table}

In addition, we compared the SP search procedures of HSFL and FedAdapt as shown in Table \ref{tab:sp-selection}. The forth column ``\#Rounds'' gives the number of rounds taken for these two frameworks to converge on the optimal SP.
We observed from the table that in all cases HSFL takes fewer rounds to find the optimal SPs. 
For example, when \#Clients is 30, the RL agent for SP selection in FedAdapt is not converged yet even after over 1000 rounds. %
In contrast, HSFL finds the optimal SP for all $30$ clients before the second round, which again demonstrates the better scalability of HSFL.  This is because FedAdapt uses a central RL agent to search the optimal SPs for all clients, which becomes a performance bottleneck as the number of clients grows. In contrast, the LinUCB-based SP selection in HSFL is a distributed scheme that allows each client device individually determines its own optimal SP therefore is more scalable than FedAdapt.

\begin{figure}[!tbp]
\centerline{\includegraphics[width=8cm]{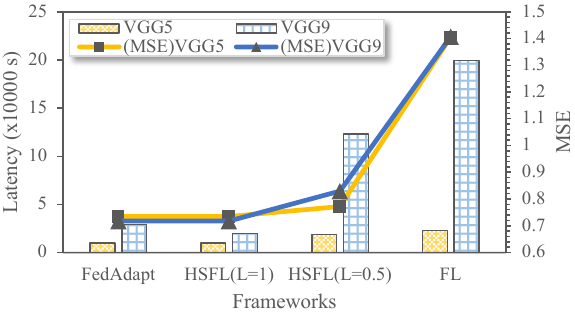}}
\caption{Comparison of privacy leakage and corresponding latency.}
\label{fig:privacy_comparison}
\end{figure}

\textbf{Privacy Leakage Evaluation.} In our experiments, we also evaluated the privacy protection of the inverse efficacy constraint in HSFL and examined its impact on training latency performance. We used the average mean square error 
(MSE=$\sum_{x\in D} \Vert x - \tilde{x}\Vert^2 / (nm)$, where $m$ is the dimension of $x$, $D$ is the training dataset, and $n=|D|$)
between the raw data and inverted ones for measuring privacy leakage as in \cite{FIL-DRA-22}, and the obtained results are plotted as the dotted lines in Fig.~\ref{fig:privacy_comparison}. Specifically, a low reconstruction MSE means a more effective data reconstruction attack thus weaker privacy protection. We tested privacy leakage as the DNN model reaches 80\% accuracy and adopted two privacy leakage requirements for HSFL: $L=1$ (no privacy constraint) and $L=0.5$. 
As is shown by the yellow and black lines in Fig.~\ref{fig:privacy_comparison}, the privacy protection of HSFL($L$=0.5) is better than that of HSFL($L$=1) and FedAdapt, which verified that the inverse efficacy constrained for SP selection in HSFL enhances privacy protection. %

Moreover, we compared the latency of HSFL with the baselines (FL and FedAdapt) frameworks for both VGG5 and VGG9, as shown in Fig.~\ref{fig:privacy_comparison}. The one-client setting on HPC was used for measuring the latency for all frameworks. As we can see, adding an inverse efficacy constraint in HSFL increases its latency and makes it higher than that of FedAdapt (which has no privacy protection). This is expected because such a constraint limits the search space for the optimal SP to minimize latency. For example, in this experiment setting layer-1 is the optimal SP for both VGG5 and VGG9 but is excluded by a privacy leakage constraint $L=0.5$; therefore, the other SPs selected with the constraint are less effective in latency reduction. On the other hand, Fig.~\ref{fig:privacy_comparison} shows that HSFL($L$=0.5) still has lower latency compared to FL, which indicates that the SP selection with the inverse efficacy in HSFL is still effective in improving latency performance. In summary, the obtained results indicate that HSFL achieves a good balance between latency reduction and privacy protection and thus maintains the advantage of hybrid SL-FL over vanilla FL.

\begin{figure}[!tpb]
\centering
\subfloat[Per-round testing accuracy]{\includegraphics[width=4cm]{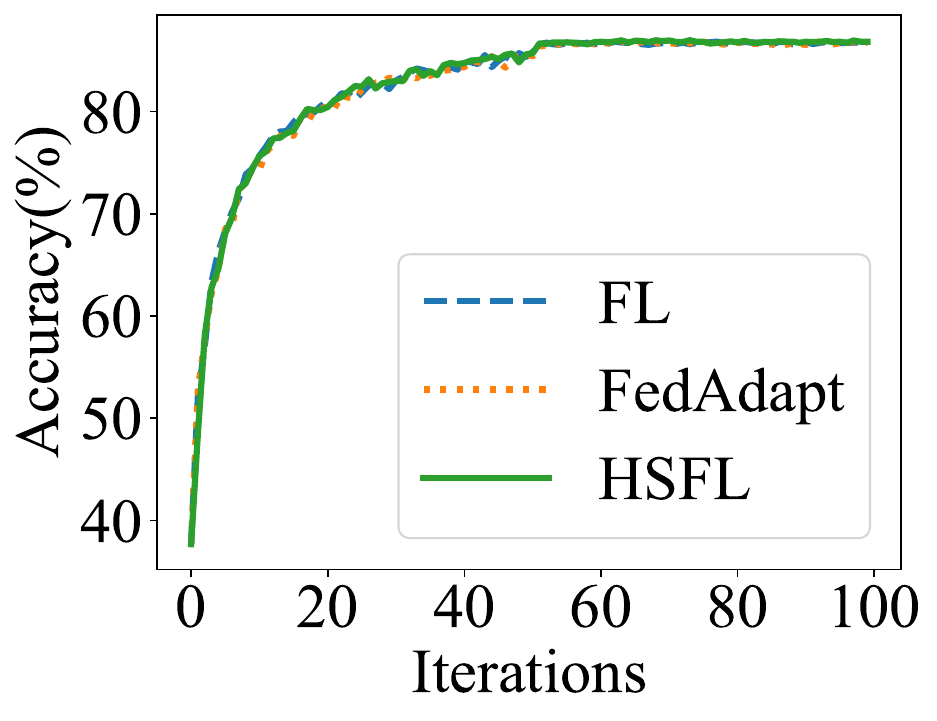}
\label{fig:exp-accuracy-iterations}}
\hfil
\subfloat[Per-latency testing accuracy]{\includegraphics[width=4cm]{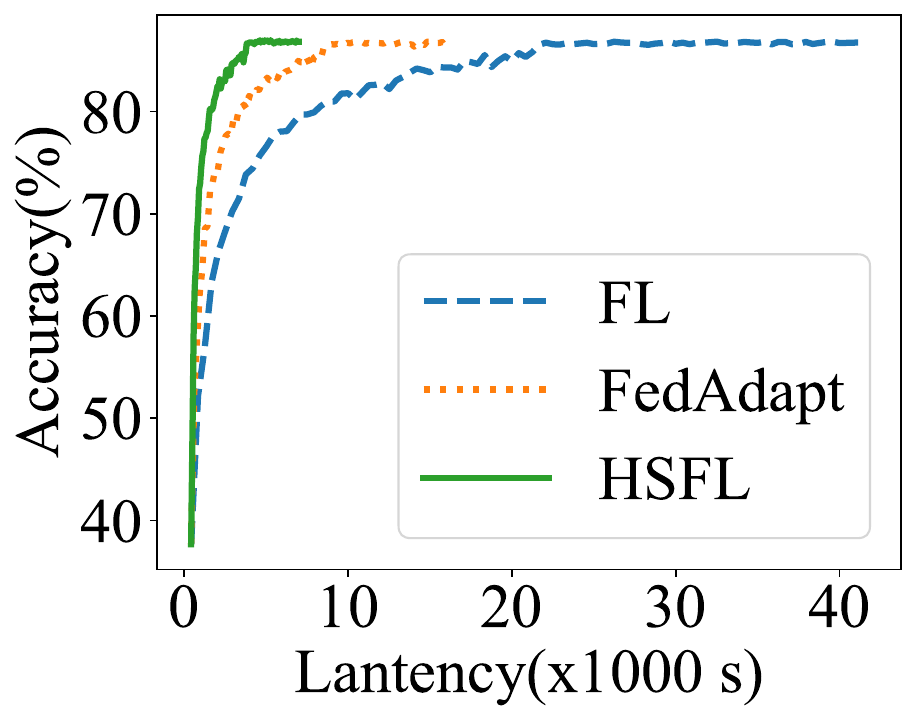}
\label{fig:exp-accuracy-latency}}
\caption{Comparison of model convergence.}
\label{fig:exp-accuracy}
\end{figure}

\textbf{Convergence Evaluation.} We compared the convergence rate and model accuracy of HSFL with those of FedAdapt and FL. The obtained results are depicted in Fig.~\ref{fig:exp-accuracy} that give the convergence curves respective to training iterations and training latency. Fig.~\ref{fig:exp-accuracy-iterations} gives identical curves for all the tested frameworks, which indicates that HSFL has the same convergence rate and achieves the same level of model accuracy as FL and FedAdapt do. However, Fig.~\ref{fig:exp-accuracy-latency} shows that HSFL converges to the same level of accuracy with much shorter latency compared to FedAdapt and FL, which verified the effectiveness of the SP selection in HSFL for minimizing the latency of each training round. 

\section{Conclusion}\label{sec6}
In this paper, we proposed a new hybrid SL-FL framework HSFL for resource-constrained IoT, which is integrated with adaptive SP selection to offload a part of model training to the edge server. A hierarchical version of HSFL has also been proposed to cater to the end-edge-cloud architecture in a large-scale IoT. In addition, we developed a method for estimating the layer-wise latency with a linear model and designed the inverse efficacy metric for measuring privacy leakage, based on which we formulated an optimization problem to minimize the latency under privacy constraints. Then, we transformed the problem into a contextual bandit problem and designed a LinUCB-based algorithm to get the optimal SP. We have conducted extensive experiments on both a lab-based testbed and an HPC platform to evaluate the proposed HSFL. The obtained experiment results validate the superiority of HSFL over the state-of-the-art benchmarks in terms of training latency, efficiency, scalability, and privacy protection. 

We focused on layer-wise model decomposition in this paper. %
In future work, we plan to further investigate intra-layer decomposition (e.g., the features-partition paradigm in vertical federated learning) for more feasible model parallelism and the deployment of the resulting sub-models on the end-edge-cloud architecture to accelerate collaborative training. 
We will also explore adaptive privacy leakage quantification at different training rounds to dynamically adjust the SP in a fine-grained manner.

\section*{Acknowledgment}
The work of this paper is supported by the National Key Research and Development Program of China (2022YFC3302300, 2021YFC3300600), National Natural Science Foundation of China under Grant (No.92046024, 92146002, 61873309), and Shanghai Science and Technology Innovation Action Plan Project under Grant (No.22510761000).

\bibliographystyle{IEEEtran}
\bibliography{HSFL}

\end{document}